\documentclass[aps,pre,reprint,amsmath,amssymb]{revtex4-1}
\usepackage[pdftex]{graphicx}
\usepackage{xcolor}

\usepackage{txfonts}

\usepackage{url}
\usepackage{enumitem}
\usepackage{tabularx}
\usepackage{here}

\usepackage{mathtools}
\usepackage{bm}
\newcommand{\widebar}[1]{\overline{#1}}
\usepackage{stmaryrd}

\usepackage{algpseudocode}
\makeatletter
\newcounter{algorithm}
\renewcommand{\thealgorithm}{\arabic{algorithm}}
\def\fps@algorithm{tbp}
\def\ftype@algorithm{4}
\def\ext@algorithm{loa}
\def\fnum@algorithm{Algorithm~\thealgorithm}
\newenvironment{algorithm}[1][tbp]{\@float{algorithm}[#1]}{\end@float}
\makeatother

\usepackage[unicode, hidelinks]{hyperref}
\usepackage{zref-clever}
\zcsetup{lang=english, cap=true, abbrev=true, nameinlink=false}
\zcRefTypeSetup{section}{
  Name-sg-ab = Sect. ,
  name-sg-ab = Sect. ,
  Name-pl-ab = Sects. ,
  name-pl-ab = Sects. ,
}
\NewDocumentCommand{\cref}{m}{\zcref{#1}}
\NewDocumentCommand{\Cref}{m}{\zcref[S]{#1}}

\usepackage{natbib}

\newcommand{\argmin}{\mathop{\rm arg\,min}\limits}

\newcommand{\tsor}[1]{\mathbf{#1}}
\newcommand{\ts}{\mathsf{T}}
\newcommand{\matvec}[2]{\begin{bmatrix} #1 & \cdots & #2 \end{bmatrix}}
\newcommand{\rowvec}[1]{\begin{bmatrix} #1 \end{bmatrix}}
\newcommand{\matbb}[1]{\left\llbracket #1 \right\rrbracket}

\newcommand{\ndim}{d}
\newcommand{\ndic}{N_{\mathrm{dic}}}
\newcommand{\ndata}{N_{\mathrm{data}}}
\newcommand{\stime}{T_{\mathrm{s}}}

\begin{document}

\title{An Incremental Tensor Train Decomposition for Online Extended Dynamic Mode Decomposition}
\author{Tatsuya Kishimoto and Jun Ohkubo}

\affiliation{Graduate School of Science and Engineering, Saitama University, Sakura, Saitama 338--8570, Japan}

\begin{abstract}
In recent years, there has been increasing attention to data-driven methods for analyzing dynamical systems in physics, such as extended dynamic mode decomposition (EDMD) and its online variants.
However, for high-dimensional systems, conventional methods require memory that grows exponentially with the state dimension, because they store the Koopman matrix explicitly.
We propose an incremental tensor train (TT) decomposition method for online EDMD with weighted and windowed updates.
The method represents the Koopman matrix in TT format and updates it as new data arrive.
Incremental singular value decomposition (SVD) updates the SVD factors of the coefficient matrices.
For weighted updates, a compressed matrix avoids explicitly storing the growing matrices of right singular vectors.
Numerical experiments on coupled van der Pol oscillators and a 10-dimensional Lorenz--96 system demonstrate that both variants of the method adapt their one-step state predictions to changes in system parameters.
These results also demonstrate the effectiveness of the proposed method for a higher-dimensional system.
\end{abstract}

\maketitle

\section{Introduction}
\label{sec:intro}
Data-driven approaches to dynamical systems have attracted considerable attention in various research fields.
Analyzing dynamical systems is often challenging because of their inherent nonlinearity.
In this paper, we focus on methods based on the Koopman operator framework \cite{koopman_1931_hamiltonian}, which has been applied in fields such as molecular dynamics, meteorology, and economics.
This framework represents nonlinear dynamics through a linear operator acting on observables, enabling the use of linear analysis techniques.
Since the Koopman operator is infinite-dimensional, a finite-dimensional approximation is required for numerical computation.

To this end, several data-driven algorithms have been proposed.
Dynamic mode decomposition (DMD) \cite{rowley_2009_spectral,schmid_2010_dynamic} extracts spectral information about the Koopman operator from time-series data.
Its variants have been applied to partial differential equations such as the Burgers equation.
Extended dynamic mode decomposition (EDMD) \cite{williams_2015_data} generalizes DMD by employing a dictionary of basis functions to obtain a finite-dimensional approximation.
Applications of EDMD are extensive, covering forecasting, system identification, and control; see Refs.~\cite{mezic_2021_koopman,brunton_2022_modern} for more details.

In many applications, data arrive sequentially, and system parameters may change over time.
Data-driven methods for parameterized dynamics typically require training data over the range of parameter values of interest \cite{nicolaou_2023_datadriven,lemus_2025_multiobjective}, which may not be available in advance.
Moreover, a Koopman approximation computed from a fixed batch of data becomes outdated once the parameters change.
Online methods address this issue by updating the approximation as new data arrive.
Online DMD tracks time-varying systems by downweighting older snapshots or by using a sliding window \cite{zhang_2019_online}, and a variant based on incremental singular value decomposition (SVD) has been applied to EEG data \cite{alfatlawi_2020_incremental}.

When tensor-product dictionaries are used, the dictionary size grows exponentially with the state dimension.
This leads to high computational costs and memory requirements in conventional matrix formulations.
Low-rank tensor formats provide compact representations of these dictionaries and the associated data.
Prominent examples include the canonical format \cite{carroll_1970_analysis}, the Tucker format \cite{tucker_1966_mathematical}, and the tensor train (TT) format \cite{oseledets_2009_new,oseledets_2011_tensortrain}.
These formats represent high-dimensional tensors as networks of lower-dimensional components.
The TT format is also known as the matrix product state (MPS) representation \cite{perez-garcia_2007_matrix,schollwock_2011_densitymatrix} in quantum physics.
It has been applied in many fields, such as machine learning \cite{novikov_2015_tensorizing} and the numerical solution of partial differential equations \cite{chertkov_2021_solution}.
Several methods have also been proposed for constructing and updating TT approximations from streaming data \cite{liu_2021_incremental,aksoy_2024_incremental,kressner_2023_streaming}.
For example, tensor train incremental core expansion (TT-ICE) \cite{aksoy_2024_incremental} incrementally updates the TT factors by adaptively expanding the cores as new data arrive.
In Ref.~\cite{kressner_2023_streaming}, streaming tensor train approximation (STTA) is proposed to construct TT approximations from two-sided random sketches in a single pass over the data.

Recent studies have leveraged such formats to represent the Koopman operator and its eigenfunctions in high-dimensional settings \cite{klus_2018_tensorbased,nuske_2021_tensorbased,lucke_2022_tgedmd}.
For example, the AMUSEt algorithm \cite{nuske_2021_tensorbased} efficiently computes Koopman eigenfunctions in TT format.
The tgEDMD method \cite{lucke_2022_tgedmd} combines gEDMD with the TT format to approximate the infinitesimal generator of the Koopman operator.
In Ref.~\cite{ma_2026_online}, an online TT-based DMD framework is also proposed for updating the reduced operator and computing DMD modes.
However, an online EDMD method that uses a tensor-product dictionary and directly updates the corresponding Koopman matrix in TT format has not yet been proposed.
Simply combining EDMD with the incremental TT algorithms mentioned above does not yield such a method.
These algorithms approximate each dictionary tensor separately as a data tensor, but they provide neither the SVDs of the dictionary tensors in TT format nor the coupling between them, both of which are essential for computing the Koopman matrix.

To address this gap, we propose an incremental TT decomposition method for online EDMD with weighted and windowed updates.
We maintain two TT representations, one for the lifted current states and one for the lifted next states, each consisting of an orthonormal TT basis and the SVD of its coefficient matrix.
As new snapshot pairs arrive, the TT bases are expanded as needed, and the SVD factors are updated via incremental SVD \cite{brand_2006_fast}.
The two representations are coupled only through a small matrix formed from their right singular vectors.
The Koopman matrix is therefore obtained in TT format by tensor contractions without forming the full matrix.
In the weighted variant, this coupling matrix is updated directly, so the right singular vectors, whose size grows with the number of data points, need not be stored.
In the windowed variant, the oldest snapshot pair in a fixed-size window is replaced by the newest one.
We demonstrate the effectiveness of the proposed method through numerical experiments on coupled van der Pol (vdP) oscillators and a 10-dimensional Lorenz--96 system.
In both systems, a system parameter is switched during online updating, and the Lorenz--96 system also serves as a benchmark for higher-dimensional dynamics.

This paper is organized as follows.
In \cref{sec:background_koopman}, we review Koopman theory, EDMD and its online updates, and TT representations of the Koopman matrix.
In \cref{sec:proposed}, we present the proposed method for incremental TT decomposition in online EDMD.
In \cref{sec:experiments}, we demonstrate the effectiveness of the proposed method through numerical experiments.
Finally, we conclude the paper in \cref{sec:conclusion}.

\section{Koopman Operator Approximation and Tensor-train Representations}
\label{sec:background_koopman}

  \subsection{Koopman theory and EDMD}
  \label{ssec:edmd}
  We consider a discrete-time dynamical system defined by
  \begin{equation}
    \bm{x}_{t+1} = \bm{f}(\bm{x}_t),
  \end{equation}
  where $\bm{x}_t \in \mathbb{R}^\ndim$ is the state at time $t$, and $\bm{f}: \mathbb{R}^\ndim \to \mathbb{R}^\ndim$ defines the nonlinear dynamics.
  The Koopman operator $\mathcal{K}$ is an infinite-dimensional linear operator acting on observable functions $g: \mathbb{R}^\ndim \to \mathbb{C}$ and is defined by
  \begin{equation}
    \mathcal{K}g = g \circ \bm{f}.
  \end{equation}
  The Koopman operator thus provides a linear framework for analyzing nonlinear dynamics through observables.

  To obtain a finite-dimensional approximation, we consider the subspace $\mathcal{F}_N \subset \mathcal{F}$ spanned by the basis functions $\left\{\psi_1, \dots, \psi_{\ndic}\right\}$.
  We define the dictionary as
  \begin{equation}
    \bm{\psi}(\bm{x}) = \matvec{\psi_1(\bm{x})}{\psi_{\ndic}(\bm{x})}^\ts,
  \end{equation}
  where $\psi_i$ is the $i$th basis function.
  Note that in Ref.~\cite{williams_2015_data}, the dictionary is defined as a row vector, but in this paper, we consider it as a column vector.
  Given $\ndata$ snapshot pairs $\{(\bm{x}_i, \bm{y}_i)\}_{i=1}^{\ndata}$ with $\bm{y}_i = \bm{f}(\bm{x}_i)$, we define the data matrices as $X = [\bm{x}_1, \dots, \bm{x}_{\ndata}]$ and $Y = [\bm{y}_1, \dots, \bm{y}_{\ndata}]$.
  EDMD approximates the Koopman operator by a matrix $K \in \mathbb{R}^{\ndic \times \ndic}$ that solves
  \begin{equation}
    \label{eq:koopman_mat_def}
    K = \argmin_{\widetilde{K}} \sum_{i=1}^{\ndata} \| \bm{\psi}(\bm y_i) - \widetilde{K} \bm{\psi}(\bm x_i) \|^2.
  \end{equation}
  A least-squares minimizer is given by
  \begin{equation}
    K = \Psi(Y) \Psi(X)^+,
  \end{equation}
  where $\Psi(X) = [\bm{\psi}(\bm{x}_1), \dots, \bm{\psi}(\bm{x}_{\ndata})]$, $\Psi(Y) = [\bm{\psi}(\bm{y}_1), \dots, \bm{\psi}(\bm{y}_{\ndata})]$, and $\Psi(X)^+$ denotes the Moore--Penrose pseudoinverse of $\Psi(X)$.

  When a new state $\bm x$ arrives, the predicted dictionary vector is $\widehat{\bm\psi(\bm y)} = K\bm\psi(\bm x)$.
  To predict the state at the next time step, we include the full-state observables $g_k(\bm x)=x_k$, $k=1,\ldots,\ndim$, in the dictionary.
  If $\psi_j(\bm x) = g_k(\bm x)$, the corresponding one-step state prediction is then given by
  \begin{equation}
    \label{eq:state_prediction}
    \widehat{y}_k = \widehat{\psi_j(\bm y)} = \left[K\bm\psi(\bm x)\right]_{j}.
  \end{equation}

  \subsection{Online EDMD}
  \label{ssec:online_edmd}
  In many applications, snapshot pairs arrive sequentially, making it desirable to update the Koopman operator approximation without recomputing it from the full dataset.
  Online EDMD \cite{zhang_2019_online} addresses this need by recursively updating the Koopman matrix $K$ and an auxiliary matrix as new snapshot pairs arrive.

  Given $k$ snapshot pairs, let $X_k = [\bm{x}_1,\dots,\bm{x}_k]$ and assume that $\Psi(X_k)$ has full row rank.
  We define the intermediate matrix $P_k$ as
  \begin{equation}
    P_k = \left(\Psi(X_k)\Psi(X_k)^\ts\right)^{-1}.
  \end{equation}
  Upon receiving a new snapshot pair $(\bm x_{k+1}, \bm y_{k+1})$, we update the intermediate matrix to obtain $P_{k+1}$ as follows:
  \begin{equation}
    P_{k+1} = P_k - \gamma_{k+1}P_k \bm{\psi}(\bm{x}_{k+1}) \bm{\psi}(\bm{x}_{k+1})^\ts P_k,
  \end{equation}
  where
  \begin{equation}
    \gamma_{k+1} = \frac{1}{1 + \bm{\psi}(\bm{x}_{k+1})^\ts P_k \bm{\psi}(\bm{x}_{k+1})}.
  \end{equation}
  The Koopman matrix $K$ is then updated as
  \begin{equation}
    K_{k+1} = K_k + \gamma_{k+1} \left( \bm{\psi}(\bm{y}_{k+1}) - K_k \bm{\psi}(\bm{x}_{k+1}) \right) \bm{\psi}(\bm{x}_{k+1})^\ts P_k.
  \end{equation}
  Since $P_k$ and $K_k$ are dense $\ndic \times \ndic$ matrices with $\ndic^2$ entries each, storing and updating them becomes infeasible for high-dimensional systems because the dictionary size $\ndic$ grows exponentially with the state dimension.
  For example, for the dictionary of size $\ndic = 4^{10}$ used in \cref{ssec:incr_lorenz_exp}, each of these matrices has approximately $1.1\times 10^{12}$ entries.

  \subsection{TT format}
  \label{ssec:tt_format}
  The choice of the finite-dimensional subspace $\mathcal{F}_N$ is critical to the quality of the Koopman operator approximation.
  A common way to construct a rich approximation space is to take tensor products of functions from subspaces of moderate dimension.
  Here, we briefly introduce the TT format; see Ref.~\cite{oseledets_2011_tensortrain} for details.

  Consider a tensor $\tsor{T}$.
  For our purposes, a tensor can be viewed as a multidimensional array with $p$ indices:
  \begin{equation}
    \tsor{T}_{i_1,\dots,i_p} \in \mathbb{R}.
  \end{equation}
  The number of indices $p$ is called the \emph{order} of the tensor.
  Each index corresponds to a \emph{mode}, with size $n_k$ for the $k$th mode.
  The tensor product of $p$ vectors $\bm{v}^{(k)} \in \mathbb{R}^{n_k}$ is defined by
  \begin{equation}
    \tsor{T} = \bigotimes_{k=1}^p \bm{v}^{(k)}, \quad \tsor{T}_{i_1,\dots,i_p} = \prod_{k=1}^p v^{(k)}_{i_k},
  \end{equation}
  which generalizes the outer product of two vectors.
  A tensor of this form is called a rank-one tensor.
  We also use the same symbol for the Kronecker product of matrices.
  For vectors, the Kronecker product gives a vectorized representation of their tensor product.
  For example, for two vectors $\bm a \in \mathbb{R}^m$ and $\bm b \in \mathbb{R}^n$, the Kronecker product can be written as
  \begin{equation}
    \bm a \otimes \bm b =
    \begin{bmatrix}
      a_1 \bm b\\
      \vdots\\
      a_m \bm b
    \end{bmatrix}
    =
    \begin{bmatrix}
      a_1 b_1\\
      \vdots\\
      a_1 b_n\\
      \vdots\\
      a_m b_1\\
      \vdots\\
      a_m b_n
    \end{bmatrix}
    \in \mathbb{R}^{mn}.
  \end{equation}
  The resulting vector has length $mn$; repeated Kronecker products lead to vectors whose lengths grow exponentially with the number of factors.

  Every tensor can be expressed as a finite linear combination of rank-one tensors, but the required number of terms may be exponentially large.
  Many tensors of practical interest admit accurate approximations with relatively few parameters.
  A variety of compact representations, known as tensor formats, have been proposed.
  Here, we focus on the TT format, in which a tensor is represented via contractions of lower-order tensors.
  A tensor $\tsor{T}$ is said to be in the TT format if
  \begin{equation}
    \label{eq:tt_format_elem}
    \tsor{T}_{i_1,\dots,i_d} =
    \sum_{k_0=1}^{r_0}\cdots\sum_{k_d=1}^{r_d}
    \tsor{T}^{(1)}_{k_0,i_1,k_1}\cdots
    \tsor{T}^{(d)}_{k_{d-1},i_d,k_d}.
  \end{equation}
  \Cref{eq:tt_format_elem} specifies the entry of $\tsor{T}$ at the indices $i_1, \dots, i_d$.
  We also write the TT representation as
  \begin{equation}
    \tsor{T} =
    \sum_{k_0=1}^{r_0}\cdots\sum_{k_d=1}^{r_d}
    \tsor{T}^{(1)}_{k_0,:,k_1}\otimes\cdots\otimes
    \tsor{T}^{(d)}_{k_{d-1},:,k_d},
  \end{equation}
  which represents the tensor $\tsor{T}$ as a sum of rank-one tensors formed by tensor products of vectors.
  The third-order tensors $\tsor{T}^{(k)} \in \mathbb{R}^{r_{k-1}\times n_k \times r_k}$ are called TT cores, and the integers $r_k$ are called TT ranks ($k=0,\dots,d$).
  The boundary ranks satisfy $r_0=r_d=1$.
  The TT ranks strongly affect both the representational power of the TT format and the storage cost.

  To represent a TT core as a matrix, we group its modes into row and column indices.
  For a TT core $\tsor{T}^{(k)} \in \mathbb{R}^{r_{k-1}\times n_k\times r_k}$, the left and right matricizations have the following dimensions:
  \begin{equation}
    \mathcal{L}(\tsor{T}^{(k)}) \in \mathbb{R}^{r_{k-1}n_k \times r_k}, \quad
    \mathcal{R}(\tsor{T}^{(k)}) \in \mathbb{R}^{r_{k-1} \times n_k r_k}.
  \end{equation}

  TT cores can also be viewed as matrices whose entries are vectors.
  For a tensor $\tsor{T} \in \mathbb{R}^{n_1 \times \cdots \times n_d}$ represented in TT format with cores $\tsor{T}^{(k)} \in \mathbb{R}^{r_{k-1}\times n_k\times r_k}$, we write a single core as
  \begin{equation}
    \matbb{\tsor{T}^{(k)}} =
    \left\llbracket
    \begin{array}{ccc}
    \tsor{T}^{(k)}_{1,:,1} & \cdots & \tsor{T}^{(k)}_{1,:,r_k} \\
    \vdots & \ddots & \vdots \\
    \tsor{T}^{(k)}_{r_{k-1},:,1} & \cdots & \tsor{T}^{(k)}_{r_{k-1},:,r_k}
    \end{array}
    \right\rrbracket.
  \end{equation}
  We then use the notation $\tsor{T} = \matbb{\tsor{T}^{(1)}} \otimes \cdots \otimes \matbb{\tsor{T}^{(d)}}$ for the TT representation of $\tsor{T}$.
  This notation can be regarded as a generalization of standard matrix multiplication.
  Here, scalar multiplication is replaced by tensor products of vector entries, with summation over the shared indices.

  In the following, We write $\tsor{T}\tsor{U}$ for the contraction of the last mode of $\tsor{T}$ with the first mode of $\tsor{U}$:
  \begin{equation}
    \tsor{T}\tsor{U}=\sum_{k=1}^{r} \tsor{T}_{\cdots,k}\otimes \tsor{U}_{k,\cdots}.
  \end{equation}

  \subsection{Koopman matrix in TT format}
  \label{ssec:tt_koopman}
  Tensor-product dictionaries allow EDMD data and operators to be represented in the TT format \cite{nuske_2021_tensorbased}.
  Let $\bm\psi_i(x_i)\in\mathbb R^{n_i}$ be the one-dimensional dictionary for the $i$th variable.
  We define the dictionary tensor $\tsor{\Psi}(\bm x) \in \mathbb{R}^{n_1 \times \dots \times n_{\ndim}}$ as
  \begin{equation}
    \label{eq:dict_def}
    \tsor{\Psi}(\bm x)=\bigotimes_{i=1}^{\ndim}\bm\psi_i(x_i),
    \qquad \ndic=\prod_{i=1}^{\ndim}n_i,
  \end{equation}
  where $\bm\psi_i(x_i)=[\psi_{i,1}(x_i),\ldots,\psi_{i,n_i}(x_i)]^\ts$.
  The dictionary tensor for one state has TT rank one.
  Stacking these tensors along a sample mode gives $\tsor{\Psi}(X)\in\mathbb R^{n_1\times\cdots\times n_d\times\ndata}$.
  Grouping the first $d$ modes into a row index, using the same dictionary ordering as $\bm\psi(\bm x)$, recovers the matrix $\Psi(X)$.

  The compact SVDs of the dictionary matrices can be written in tensor form as
  \begin{equation}
    \label{eq:tt_global_svd}
      \tsor{\Psi}(X)=\tsor{Q}_X\Sigma_X V_X^\ts,\qquad
      \tsor{\Psi}(Y)=\tsor{Q}_Y\Sigma_Y V_Y^\ts.
  \end{equation}
  Here, $\tsor{Q}_X$ and $\tsor{Q}_Y$ are TT representations of the left singular vectors, and $V_X$ and $V_Y$ contain the right singular vectors.
  The diagonal matrices $\Sigma_X$ and $\Sigma_Y$ contain the singular values of $\Psi(X)$ and $\Psi(Y)$, respectively.
  The matricization of $\tsor{Q}_X$ has size $\ndic\times r_X$ and orthonormal columns, where $r_X=\operatorname{rank}\Psi(X)$; the $Y$ factors are defined analogously.
  Transposes of these tensors denote transposes of the corresponding matricizations.
  Substitution into the EDMD solution gives
  \begin{equation}
    \label{eq:koopman_tt_background}
      \tsor{K}
      =\tsor{\Psi}(Y)\tsor{\Psi}(X)^+
      =\tsor{Q}_Y\Sigma_Y(V_Y^\ts V_X)\Sigma_X^{-1}\tsor{Q}_X^\ts.
  \end{equation}
  This factorization represents the Koopman matrix through TT factors and contractions over singular-vector indices.

  The tensor $\tsor{K}$ has $d$ output dictionary modes and $d$ input dictionary modes.
  For output and input multi-indices $\bm i=(i_1,\ldots,i_d)$ and $\bm j=(j_1,\ldots,j_d)$, the predicted dictionary tensor is
  \begin{equation}
    \label{eq:tt_dictionary_prediction}
    \widehat{\tsor{\Psi}}(\bm y) = \tsor{K}\tsor{\Psi}(\bm x),\qquad
    \widehat{\tsor{\Psi}}_{\bm i}(\bm y) = \sum_{\bm j}\tsor{K}_{\bm i,\bm j}\tsor{\Psi}_{\bm j}(\bm x),
  \end{equation}
  where the sum runs over all input indices, $1\le j_\ell\le n_\ell$.
  Thus, this product contracts all input dictionary modes.
  If each local dictionary satisfies $\psi_{i,1}(s)=1$ and $\psi_{i,2}(s)=s$, the state extraction in \cref{eq:state_prediction} becomes
  \begin{equation}
    \label{eq:tt_state_prediction}
    \widehat y_j = \widehat{\tsor{\Psi}}_{\bm\alpha^{(j)}}(\bm y),\qquad
    \alpha^{(j)}_\ell=
    \begin{cases}
      2,&\ell=j,\\
      1,&\ell\ne j.
    \end{cases}
  \end{equation}
  These predictions can be evaluated by contracting the TT cores with the input dictionary vectors and fixing the output indices to $\bm\alpha^{(j)}$.
  Only the required state components need to be evaluated, without explicitly forming the full Koopman matrix or the full predicted dictionary tensor.

\section{Proposal: Incremental TT Decomposition for Online EDMD}
\label{sec:proposed}
In this section, we propose an incremental TT decomposition method for online EDMD.

  \subsection{Weighted incremental TT decomposition algorithm}
  \label{ssec:weighted_tt}
\begin{figure}[t]
    \centering
    \includegraphics[keepaspectratio, scale=0.55]{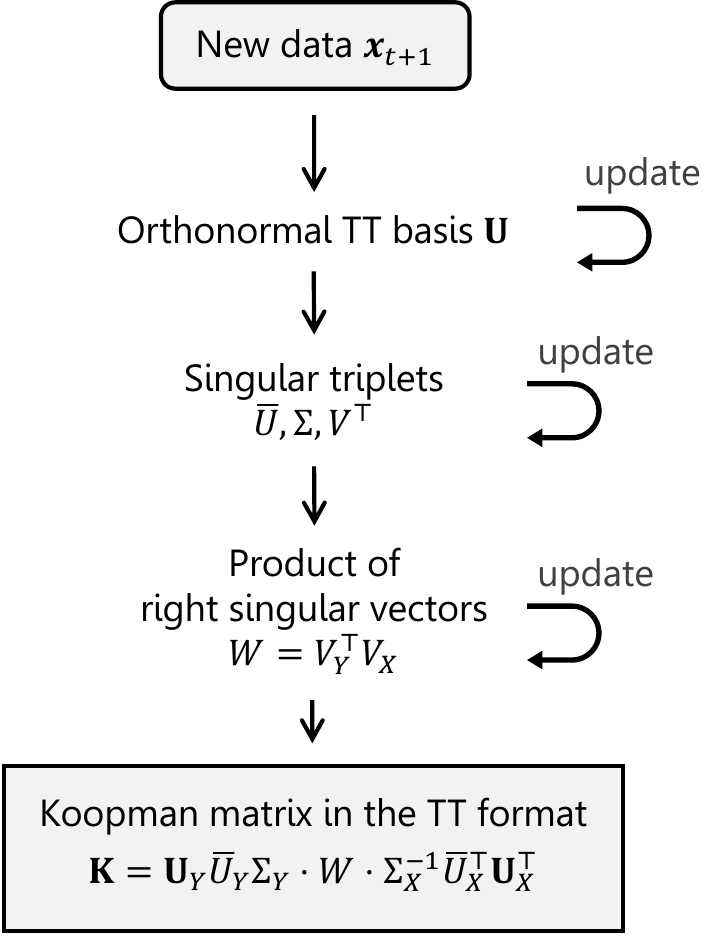}
    \caption{Overview of the proposed online update procedure.
Each new snapshot pair is processed by expanding the TT bases, embedding the existing coefficients, updating the coefficient SVDs, and updating the Koopman approximation through $W$.
These steps are performed for both the $X$ and $Y$ data.
The method updates $W$ instead of explicitly updating the right singular vectors, keeping the computational cost manageable as more data are processed.}
    \label{fig:proposed}
  \end{figure}

  With a tensor-product dictionary, the dictionary size $\ndic$ grows exponentially with the state dimension.
  The online EDMD in \cref{ssec:online_edmd}, which stores and updates $\ndic \times \ndic$ matrices, therefore becomes infeasible for high-dimensional systems.
  As discussed in \cref{sec:intro}, existing incremental algorithms update the TT approximation of a data tensor as new data are appended.
  For online EDMD, however, an approximation of the data tensor alone is not sufficient.
  As shown in \cref{eq:koopman_tt_background}, the Koopman matrix requires the SVD of $\tsor{\Psi}(X)$, which gives its pseudoinverse, and the product $V_Y^\ts V_X$, which couples the $X$ and $Y$ data.
  These quantities are essential for constructing the Koopman matrix, but they are not provided by the existing algorithms.
  Computing them from the TT approximations given by these algorithms would require an SVD of a coefficient matrix at every update, and the number of columns of this matrix grows with the number of snapshot pairs.
  The key idea of the proposed method is to combine an incremental TT decomposition, which updates an orthonormal TT basis, with incremental SVDs of the coefficient matrices in this basis.
  These incremental SVDs update the singular values and singular vectors while requiring only SVDs of small matrices.
  In this way, the Koopman approximation is maintained in the TT format and updated as new data points arrive.
  An overview of the proposed method is shown in \cref{fig:proposed}.

  We use the tensor-product dictionary and Koopman representation introduced in \cref{ssec:tt_koopman}.
  We separate the representation of the dictionary matrix into an orthonormal TT basis and a coefficient matrix:
  \begin{equation}
    \label{eq:dict_tt_svd_incr}
    \tsor{\Psi}(X_t) = \tsor{U}_{X,t} C_{X,t},
  \end{equation}
  where $\tsor{U}_{X,t}$ represents the basis in TT format and each column of $C_{X,t}$ contains the coordinates of the corresponding dictionary vector in this basis.
  We write the compact SVD of the coefficient matrix as
  \begin{equation}
    \label{eq:coeff_svd}
    C_{X,t} = \widebar{U}_{X,t}\Sigma_{X,t}V_{X,t}^\ts,
  \end{equation}
  where $\widebar{U}_{X,t}$ and $V_{X,t}$ contain its left and right singular vectors, respectively, and $\Sigma_{X,t}$ contains its positive singular values.
  Thus, $\tsor{U}_{X,t}\widebar{U}_{X,t}$ represents the left singular vectors of $\Psi(X_t)$.
  We use the same representations for $\tsor{\Psi}(Y_t)$ and its coefficient matrix $C_{Y,t}$.
  We assume that these factors have been initialized from an initial batch of snapshot pairs, with the TT cores of $\tsor{U}_{X,0}$ and $\tsor{U}_{Y,0}$ in left-orthonormal form.
  We also assume that $W_0 = V_{Y,0}^\ts V_{X,0}$, introduced below, has been computed, after which $V_{X,0}$ and $V_{Y,0}$ are discarded.

  To track changes in the dynamics, we weight the snapshot pairs with a forgetting factor $\rho$, $0<\rho<1$.
  In this subsection, $\tsor{\Psi}(X_t)$ and $\tsor{\Psi}(Y_t)$ therefore denote weighted dictionary matrices.
  At each update, their existing columns are multiplied by $\rho$, and the new column is appended without scaling, so that the coefficient matrix is updated as
  \begin{equation}
    \label{eq:rho_def}
    C_{X,t+1}=\begin{bmatrix}\rho C_{X,t} & \bm c_t\end{bmatrix},
  \end{equation}
  where $\bm c_t$ is the coefficient vector of the new snapshot.
  Since $\rho C_{X,t}=\widebar{U}_{X,t}(\rho\Sigma_{X,t})V_{X,t}^\ts$, the forgetting factor only scales the singular values and leaves $\widebar{U}_{X,t}$ and $V_{X,t}$, and hence $W_t$ introduced below, unchanged.

  When a new snapshot pair $(\bm{x}_{t+1}, \bm{y}_{t+1})$ arrives, we first expand the TT basis and compute the coefficient vector $\bm c_t$ of the new snapshot using TT-ICE \cite{aksoy_2024_incremental}.
  Since the dictionary tensor $\tsor{\Psi}(\bm{x}_{t+1})$ in \cref{eq:dict_def} is a rank-one tensor, we use a specialization of TT-ICE to rank-one updates, summarized in \cref{alg:tt_ice}.
  The TT cores are maintained in left-orthonormal form.
  For each core, the input vector is projected onto the current local basis.
  If the residual is significant according to a prescribed threshold, its normalized vector is appended to the core as a new basis vector.
  The next core is then padded with a zero slice along its first mode to match the enlarged TT rank.
  Otherwise, no basis direction is added, and the input vector is represented by its projection.

  \begin{algorithm}[t]
    \caption{TT basis expansion for a new snapshot.}
    \label{alg:tt_ice}
    \begin{algorithmic}[1]
      \Require Left-orthonormal TT basis $\tsor{U}_{X,t} = \matbb{\tsor{U}^{(1)}} \otimes \ldots \otimes \matbb{\tsor{U}^{(d)}}$, new state $\bm x_{t+1}$
      \Ensure Updated TT basis $\tsor{U}_{X,t+1}$, coefficient vector $\bm c_t$
      \State $\bm z_1 \gets \bm{\psi}_1(x_{t+1,1})$
      \For{$k = 1,\ldots,d$}
        \State $\bm c_k \gets \mathcal{L}(\tsor{U}^{(k)})^\ts \bm z_k$
        \State $\bm r_k \gets \bm z_k - \mathcal{L}(\tsor{U}^{(k)})\,\bm c_k$
        \If{$\bm r_k$ satisfies the expansion criterion}
          \State $\mathcal{L}(\tsor{U}^{(k)}) \gets \begin{bmatrix}\mathcal{L}(\tsor{U}^{(k)}) & \bm r_k/\|\bm r_k\|_2\end{bmatrix}$
          \State $\bm c_k \gets \begin{bmatrix}\bm c_k^\ts & \|\bm r_k\|_2\end{bmatrix}^\ts$
          \State Pad $\tsor{U}^{(k+1)}$ with a zero slice along its first mode (if $k<d$)
        \EndIf
        \State $\bm z_{k+1} \gets \bm c_k \otimes \bm{\psi}_{k+1}(x_{t+1,k+1})$ (if $k<d$)
      \EndFor
      \State $\bm c_t \gets \bm c_d$
    \end{algorithmic}
  \end{algorithm}

  Next, we update the SVD of the coefficient matrix.
  Since the existing basis vectors are preserved, the coefficients of previously processed snapshots along the added directions are zero.
  We therefore append zero rows to the left singular vectors,
  \begin{equation}
    \label{eq:tt_coeff_embedding}
    \widebar{U}_{X,t} \leftarrow
    \begin{bmatrix}
      \widebar{U}_{X,t}\\
      0
    \end{bmatrix},
  \end{equation}
  which leaves $\Sigma_{X,t}$ and $V_{X,t}$ unchanged.
  We then update the SVD of $C_{X,t+1}$ in \cref{eq:rho_def} by the incremental SVD \cite{brand_2006_fast} for appending a column.
  This update computes the SVD $S_X = U_{X,S}\Sigma_{X,S}V_{X,S}^\ts$ of a small matrix and updates the SVD factors from its result; see \cref{app:incr_svd_append} for the detailed algorithm.
  To keep the coefficient factors compact, we truncate the SVD of $S_X$, retaining only the leading singular values and the corresponding columns of $U_{X,S}$ and $V_{X,S}$.
  The same updates are applied to the $Y$ factors, which gives $U_{Y,S}$, $\Sigma_{Y,S}$, and $V_{Y,S}$.

  \begin{figure}[b]
    \centering
    \includegraphics[keepaspectratio, scale=0.6]{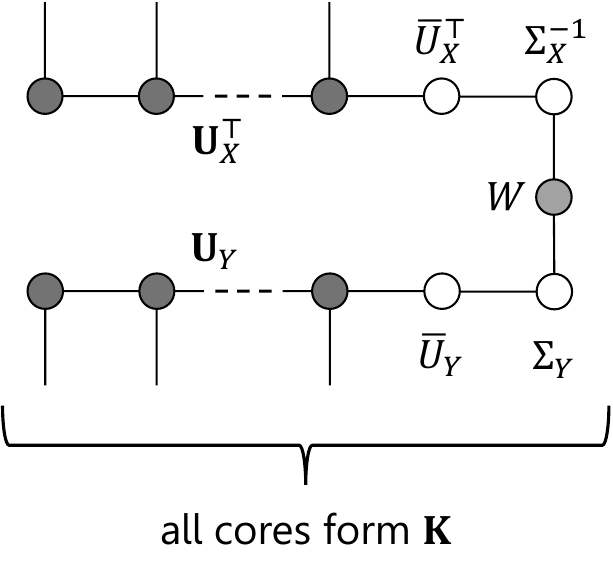}
    \caption{Tensor network representation of the Koopman matrix in the TT format.
The Koopman matrix $\tsor{K}$ is composed of the two TT bases $\tsor{U}_X$ and $\tsor{U}_Y$ and the small matrices $\widebar{U}_X$, $\widebar{U}_Y$, $\Sigma_X$, $\Sigma_Y$, and $W$, which act as cores without physical modes.
The size of $W = V_Y^\ts V_X$ is determined by the ranks of the coefficient SVDs and does not depend on the number of data points.
During online updating, these factors are kept separately; contracting the small matrices into the adjacent cores would give a TT with $2d$ cores, each of which has one physical mode.}
    \label{fig:koopman_diagram}
  \end{figure}

  Finally, we compute the Koopman approximation from the TT bases and coefficient SVDs.
  The right singular vectors $V_{X,t}$ and $V_{Y,t}$ have as many rows as the number of processed snapshot pairs, so storing and updating them becomes increasingly expensive as data arrive.
  However, these matrices are not needed individually.
  Substituting $\tsor{Q}_{X,t}=\tsor{U}_{X,t}\widebar{U}_{X,t}$ and the analogous relation for the $Y$ factors into \cref{eq:koopman_tt_background} shows that $V_{X,t}$ and $V_{Y,t}$ enter $\tsor{K}_t$ only through the product $W_t = V_{Y,t}^\ts V_{X,t} \in \mathbb{R}^{r_{Y,t} \times r_{X,t}}$.
  Unlike those of $V_{X,t}$ and $V_{Y,t}$, the size of $W_t$ is independent of the number of snapshot pairs.
  We therefore maintain $W_t$ instead of $V_{X,t}$ and $V_{Y,t}$.
  To derive a direct update for $W_t$, we first express the right singular vectors after appending a column as
  \begin{equation}
    \label{eq:coeff_v_update}
    V_{X,t+1} = \begin{bmatrix} V_{X,t} & 0\\ 0 & 1\end{bmatrix} V_{X,S},
  \end{equation}
  and analogously for $V_{Y,t+1}$.
  Hence $W_t$ is updated as
  \begin{equation}
    W_{t+1} = V_{Y,t+1}^\ts V_{X,t+1}
    = V_{Y,S}^\ts \begin{bmatrix}
    W_t & 0\\
    0 & 1
    \end{bmatrix} V_{X,S},
  \end{equation}
  where the lower-right entry $1$ is the inner product of the columns corresponding to the new snapshot pair.
  This recurrence allows us to update $W_t$ without storing either $V_{X,t}$ or $V_{Y,t}$.
  We then use $W_{t+1}$ to update the Koopman matrix as follows:
  \begin{equation}
    \label{eq:koopman_update_inc}
    \tsor{K}_{t+1} = \tsor{U}_{Y,t+1} \widebar{U}_{Y,t+1} \Sigma_{Y,t+1} W_{t+1} \Sigma_{X,t+1}^{-1} \widebar{U}_{X,t+1}^\ts \tsor{U}_{X,t+1}^\ts.
  \end{equation}
  In practice, we neither form $\tsor{K}_{t+1}$ nor combine the small matrices; we keep the factors in \cref{eq:koopman_update_inc} separately to allow online updates.
  This factorization can be regarded as a TT whose cores are the $d$ cores of $\tsor{U}_{Y,t+1}$, the small matrices $\widebar{U}_{Y,t+1}$, $\Sigma_{Y,t+1}$, $W_{t+1}$, $\Sigma_{X,t+1}^{-1}$, and $\widebar{U}_{X,t+1}^\ts$, which act as additional cores without physical modes, and the $d$ cores of $\tsor{U}_{X,t+1}$ in reverse order, as illustrated in \cref{fig:koopman_diagram}.

  In addition to the above updates, we apply two auxiliary procedures at prescribed intervals.
  First, repeated TT-ICE updates gradually degrade the orthonormality of the TT cores of $\tsor{U}_{X,t}$ and $\tsor{U}_{Y,t}$.
  We therefore periodically reorthonormalize the TT cores by successive QR decompositions, as in the TT-SVD algorithm \cite{oseledets_2011_tensortrain}, and update the coefficient factors accordingly.
  Second, TT-ICE adds basis directions but never removes them, so the TT ranks increase as new data are processed, and reorthonormalization alone does not prevent this growth.
  We therefore also periodically recompress the entire TT representation by TT rounding followed by a truncated SVD of the last core.
  The details of these procedures are given in \cref{app:reorth_recomp}.

  \subsection{Windowed incremental TT decomposition algorithm}
  \label{ssec:windowed_tt}
  In many applications, it is desirable to emphasize recent data and discard older data.
  To this end, we develop a windowed variant of the proposed method, which maintains the $w$ most recent snapshot pairs with equal weights.
  Let $C_{X,t}$ contain the coefficients of the snapshots in the current window.
  We use the TT basis and the compact SVD of the coefficient matrix in \cref{eq:dict_tt_svd_incr,eq:coeff_svd}, and the same representations for the $Y$ factors.
  We assume that the window is initially filled with $w$ snapshot pairs and that the factors are initialized accordingly.

  When a new snapshot pair $(\bm{x}_{t+1}, \bm{y}_{t+1})$ arrives, we first expand the TT basis and embed the existing coefficients by \cref{eq:tt_coeff_embedding}, as in the weighted variant.
  We then replace the oldest column of $C_{X,t}$ with the new coefficient vector $\bm c_t$:
  \begin{equation}
    \label{eq:window_rank_one}
    C_{X,t+1} = C_{X,t} + (\bm c_t - C_{X,t}\bm e_j)\bm e_j^\ts,
  \end{equation}
  where $j$ is the index of the oldest column and $\bm e_j \in \mathbb{R}^w$ is the $j$th standard basis vector.
  The oldest column is evaluated from the SVD factors as $C_{X,t}\bm e_j = \widebar{U}_{X,t}\Sigma_{X,t}V_{X,t}^\ts\bm e_j$.
  Since \cref{eq:window_rank_one} is a rank-one modification, its SVD can be updated by the windowed incremental SVD.
  As in the weighted variant, this update computes the SVD of a small matrix $S_X$ and updates the SVD factors from its result; see \cref{app:windowed_svd} for the detailed algorithm.
  The SVD of $S_X$ is truncated as in the weighted variant, and $j$ is then advanced as $j \leftarrow (j \bmod w) + 1$.
  The same updates are applied to the $Y$ factors.

  Unlike in the weighted variant, the right singular vectors cannot be discarded, because they are needed to evaluate the oldest column to be removed.
  We therefore retain $V_{X,t}$ and $V_{Y,t}$ instead of $W_t$.
  This is feasible because these matrices always have $w$ rows and do not grow as new data arrive.
  The Koopman matrix is then given by \cref{eq:koopman_update_inc} with $W_{t+1}$ replaced by $V_{Y,t+1}^\ts V_{X,t+1}$.

  As in the weighted variant, we periodically reorthonormalize the TT cores and recompress the TT representation.
  In addition, repeated truncated rank-one updates that remove the oldest columns gradually degrade the orthonormality of $V_{X,t}$.
  To stabilize the update, we also retain the coefficient matrix $C_{X,t}$ itself, where the oldest column is overwritten by $\bm c_t$ without truncation, and periodically recompute the SVD factors directly from it.
  The details of these procedures are given in \cref{app:reorth_recomp}.

\section{Numerical Experiments}
\label{sec:experiments}
  In this section, we evaluate the weighted and windowed methods on two systems.
  We first use coupled vdP oscillators to examine whether the methods adapt their one-step state predictions to a change in a system parameter.
  For this low-dimensional system, we also compare the proposed method with a matrix-based online EDMD to assess its accuracy.
  In all experiments, the system parameter is switched to a different value at a prescribed time.
  This simple setting makes it easy to evaluate how quickly the methods adapt to the changed dynamics.
  We then apply the methods to the 10-dimensional Lorenz--96 system to examine their applicability to high-dimensional systems.
  The initialization, truncation criteria, and thresholds common to all experiments are described in \cref{app:init,app:truncation}, and the parameter values for each experiment are given in the corresponding subsection.

  \subsection{Weighted incremental updates for coupled vdP oscillators}
  \label{ssec:incr_vdp_exp}
  We consider coupled vdP oscillators defined by
  \begin{equation}
    \label{eq:coupled_duffing}
    \begin{aligned}
      \dot{x}_1 &= v_1,\\
      \dot{v}_1 &= \mu(1 - x_1^2)v_1 - x_1 - k(x_1 - x_2),\\
      \dot{x}_2 &= v_2,\\
      \dot{v}_2 &= \mu(1 - x_2^2)v_2 - x_2 - k(x_2 - x_1).
    \end{aligned}
  \end{equation}
  Here, $k$ represents the coupling strength between the two oscillators, and we set $\mu = 1$.
  For the EDMD approximation, we use a dictionary consisting of monomials of degree up to three in each variable.
  Its highest-degree term is $\prod_{i=1}^{4} x_i^3$, and the dictionary tensor is defined as
  \begin{equation}
    \tsor{\Psi}(\bm{x}) = \bigotimes_{i=1}^{4} \begin{bmatrix} 1 \\ x_i \\ x_i^2 \\ x_i^3 \end{bmatrix}.
  \end{equation}
  The forgetting factor $\rho$ is set to $1-10^{-3}$.
  We set the threshold parameters to $\epsilon_{\text{init}} = \epsilon_{\text{tt}} = \epsilon_{\text{svd}} = 10^{-6}$ and $\epsilon_{\text{pinv}} = 10^{-8}$.
  The TT cores are reorthonormalized every 10 updates, and the TT representation is recompressed every 500 updates without an upper bound on the TT ranks.

  \begin{figure}[b]
    \centering
    \includegraphics[keepaspectratio, width=1.0\linewidth]{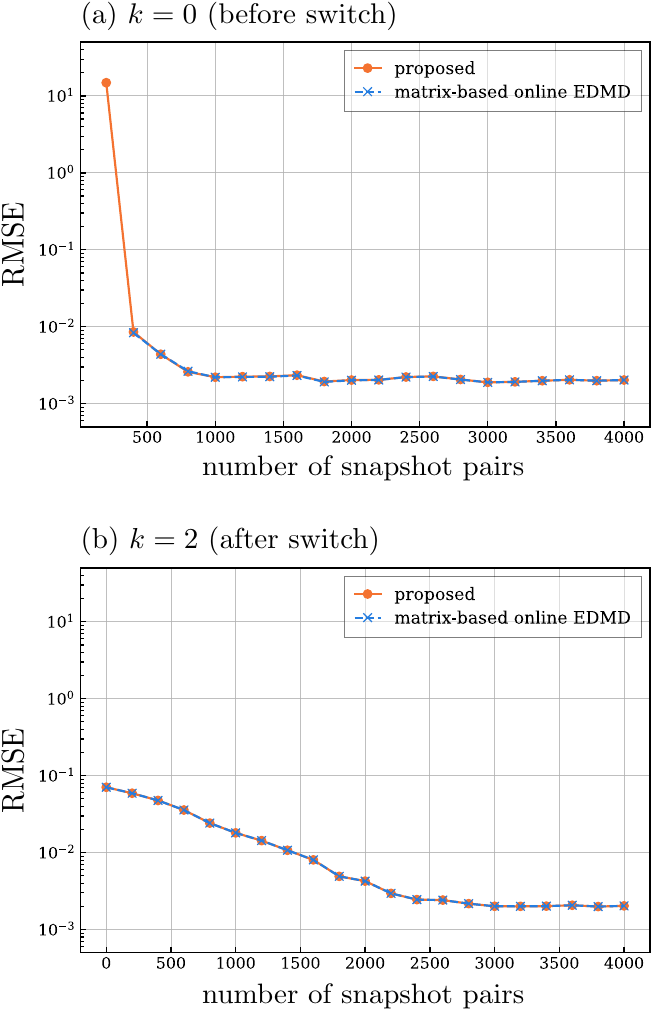}
    \caption{(Color online) RMSE of one-step state predictions during online updating for coupled vdP oscillators, evaluated on 200 test pairs every 200 snapshot pairs, for the proposed method and the matrix-based online EDMD with incremental SVD.
(a) Prediction error for $k=0$, with the first 200 (proposed) or 400 (matrix-based) of the 4,000 training pairs used for initialization and the remaining pairs for online updating.
(b) Prediction error during continued online updating with 4,000 training pairs for $k=2$.
The horizontal axis shows the number of snapshot pairs processed during the $k=0$ phase in (a) and after the parameter switch in (b), and the vertical axis shows the RMSE on a logarithmic scale.}
    \label{fig:result_inc_4dim}
  \end{figure}

  We generate trajectories by solving \cref{eq:coupled_duffing} with the Python function \verb|scipy.integrate.solve_ivp|, using the explicit Runge--Kutta method of order 5(4) (RK45).
  Both the absolute and relative tolerances are set to $10^{-8}$.
  We generate separate sets of trajectories for $k=0$ and $k=2$.
  For $k=0$, the two oscillators are uncoupled, and each evolves independently toward its own limit cycle.
  For $k=2$, the coupling term makes the motion of each oscillator depend on the other, resulting in more complex dynamics.

  For each value of $k$, we generate 4,000 training trajectories, whose initial conditions are sampled uniformly at random from a grid over $[-3, 3]$ with spacing $0.1$ for each state variable.
  From each trajectory, we obtain one snapshot pair with a time interval of $\stime = 0.02$ between the two snapshots.
  This yields a training dataset of 4,000 snapshot pairs for each parameter value.
  We also generate 200 test trajectories for each value of $k$ in the same manner, using a different random seed and excluding the initial conditions used for training.

  We compute one-step state predictions from the updated Koopman matrix $\tsor{K}$ using the tensor contraction and state extraction in \cref{eq:tt_dictionary_prediction,eq:tt_state_prediction}.
  We evaluate these predictions on the test pairs using the root mean square error (RMSE).
  For a test set $\{(\bm{x}_k,\bm{y}_k)\}_{k=1}^{N_{\mathrm{test}}}$, the RMSE is defined as
  \begin{equation}
    \label{eq:state_rmse}
    \mathrm{RMSE} = \sqrt{\frac{1}{N_{\mathrm{test}} \ndim}
      \sum_{k=1}^{N_{\mathrm{test}}} \sum_{j=1}^{\ndim}
      \left(\widehat{y}_{k,j} - y_{k,j}\right)^2}.
  \end{equation}
  Here, $N_{\mathrm{test}}$ is the number of test pairs, $\ndim$ is the state dimension, and $\widehat{y}_{k,j}$ and $y_{k,j}$ denote the predicted and true values of the $j$th component of the next state corresponding to $\bm{x}_k$, respectively.

  In this setting, the dictionary size is only $\ndic = 4^4 = 256$, so the Koopman matrix can be stored and updated as a dense matrix.
  We therefore compare the proposed method with a matrix-based online EDMD.
  For this method, we use the weighted incremental DMD \cite{alfatlawi_2020_incremental} with the dictionary vectors $\bm\psi(\bm x)$ instead of the state vectors.
  This method updates the SVD of the dictionary matrix $\Psi(X)$ by incremental SVD and updates the dense Koopman matrix directly.
  We use the same dictionary and forgetting factor as for the proposed method and evaluate its one-step state predictions in the same way.

  We initialize the proposed method with the first 200 of the 4,000 training snapshot pairs for $k=0$.
  For the matrix-based method, we use the first 400 pairs, because its initial dictionary matrix must have full row rank, which requires at least $\ndic = 256$ pairs.
  This requirement arises because the method incorporates new data only through their projections onto the current left singular vectors, so the rank does not increase from its initial value.
  Both methods are then updated online using the remaining pairs for $k=0$, followed by the 4,000 training pairs for $k=2$.

  Every 200 snapshot pairs, we compute the RMSE between the predicted and true next states on the test set.
  During each phase, we use the test set generated with the corresponding value of $k$.
  \Cref{fig:result_inc_4dim}(a) shows the RMSE during online updating for $k=0$, and \cref{fig:result_inc_4dim}(b) shows the RMSE for $k=2$.

  For the proposed method, the low RMSE at the end of online updating for $k=0$ indicates that the model provides accurate one-step state predictions for the uncoupled system.
  At the switch to $k=2$, the RMSE is higher than at the end of the $k=0$ phase because the model has been trained only on $k=0$ data.
  As online updating continues, the RMSE decreases, indicating that $\tsor{K}$ adapts to the coupled dynamics.
  In both phases, the RMSE of the proposed method is nearly identical to that of the matrix-based method.
  This confirms that the proposed method achieves prediction accuracy comparable to that of the matrix-based method.

  \subsection{Weighted incremental updates for the Lorenz--96 system}
  \label{ssec:incr_lorenz_exp}
  \begin{figure}[b]
    \centering
    \includegraphics[keepaspectratio, width=1.0\linewidth]{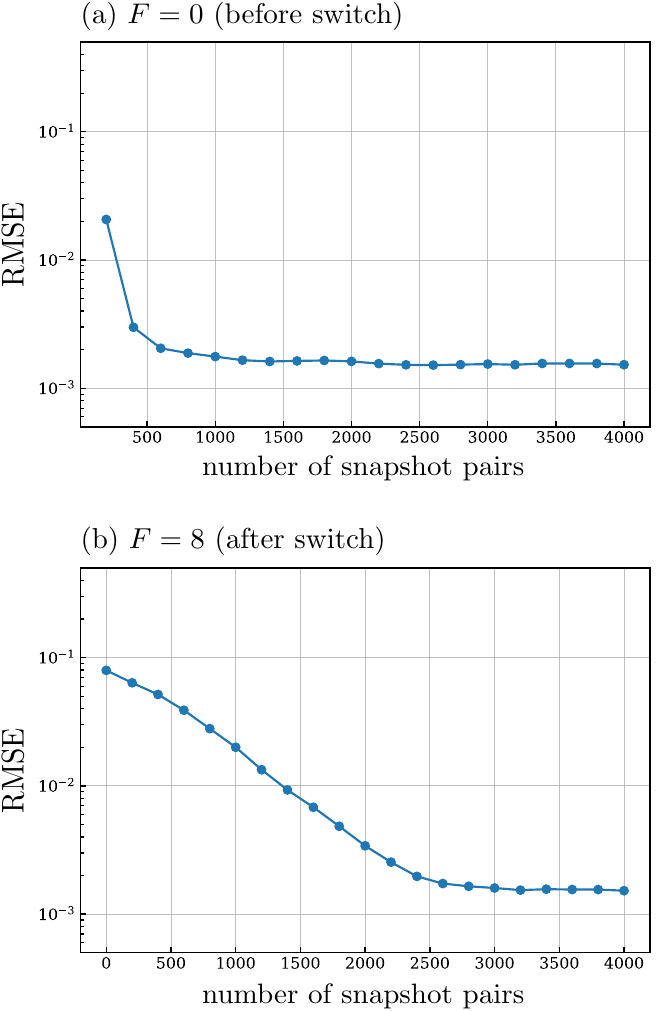}
    \caption{(Color online) RMSE of one-step state predictions during online updating for the Lorenz--96 system, evaluated on 200 test pairs every 200 snapshot pairs.
(a) Prediction error for $F=0$, with the first 200 of the 4,000 training pairs used for initialization and the remaining pairs for online updating.
(b) Prediction error during continued online updating with 4,000 training pairs for $F=8$.
The horizontal axis shows the number of snapshot pairs processed during the $F=0$ phase in (a) and after the parameter switch in (b), and the vertical axis shows the RMSE on a logarithmic scale.}
    \label{fig:result_inc_10dim}
  \end{figure}

  We next evaluate the proposed method on the 10-dimensional Lorenz--96 system \cite{lorenz_1995_predictability},
  \begin{equation}
    \label{eq:lorenz96}
    \dot{x}_i = (x_{i+1} - x_{i-2})x_{i-1} - x_{i} + F.
  \end{equation}
  Here, $i=1,\ldots,10$, with periodic indexing $x_{i+10}=x_i$.
  For $F=0$, all trajectories decay to the origin, whereas $F=8$ yields chaotic dynamics.
  We extend the cubic tensor-product dictionary from \cref{ssec:incr_vdp_exp} to ten state variables, which gives $\ndic = 4^{10} = 1{,}048{,}576$.
  In this setting, the Koopman matrix $K \in \mathbb{R}^{\ndic\times\ndic}$ has approximately $1.1\times 10^{12}$ entries, which makes it impractical to store and update explicitly in the conventional matrix formulation.
  We use the same numerical integrator, solver tolerances, and forgetting factor as in that experiment.
  We set the threshold parameters to $\epsilon_{\text{init}} = \epsilon_{\text{tt}} = \epsilon_{\text{svd}} = 10^{-5}$ and $\epsilon_{\text{pinv}} = 10^{-6}$.
  The TT cores are reorthonormalized every 10 updates.
  The TT representation is recompressed every 200 updates, with the TT ranks limited to at most 700 in the initialization and recompression.

  For each value of $F$, we generate 4,000 training snapshot pairs and 200 test pairs.
  We extract one pair from each trajectory, with a time interval of $\stime=0.01$ between the two snapshots.
  For each state variable, initial conditions are sampled uniformly from a grid over $[-8,12]$ with spacing $0.1$.
  We use different random seeds for the training and test sets and exclude the initial conditions used for training from the test set.

  We initialize $\tsor{K}$ with the first 200 of the 4,000 training pairs for $F=0$ and update it online using the remaining pairs.
  We then continue online updating with the 4,000 training pairs for $F=8$.
  Every 200 snapshot pairs, we evaluate the RMSE defined in \cref{eq:state_rmse} on the test set corresponding to the current value of $F$.

  \Cref{fig:result_inc_10dim}(a) shows the RMSE during online updating for $F=0$, and \cref{fig:result_inc_10dim}(b) shows the RMSE for $F=8$.
  The results show the same trend as for the vdP oscillators in \cref{ssec:incr_vdp_exp}.
  The RMSE decreases during the $F=0$ phase, and after the switch to $F=8$, it decreases again from a higher level as online updating continues.
  These results indicate that the weighted method also adapts to the changed dynamics in the higher-dimensional system.

  After all 8,000 snapshot pairs have been processed, all the factors representing the Koopman matrix in \cref{eq:koopman_update_inc} contain approximately $4.4 \times 10^{6}$ entries in total.
  This is more than five orders of magnitude fewer than the approximately $1.1\times 10^{12}$ entries of the dense Koopman matrix, showing that the proposed method substantially reduces the storage cost.

  \begin{figure}[b]
    \centering
    \includegraphics[keepaspectratio, width=1.0\linewidth]{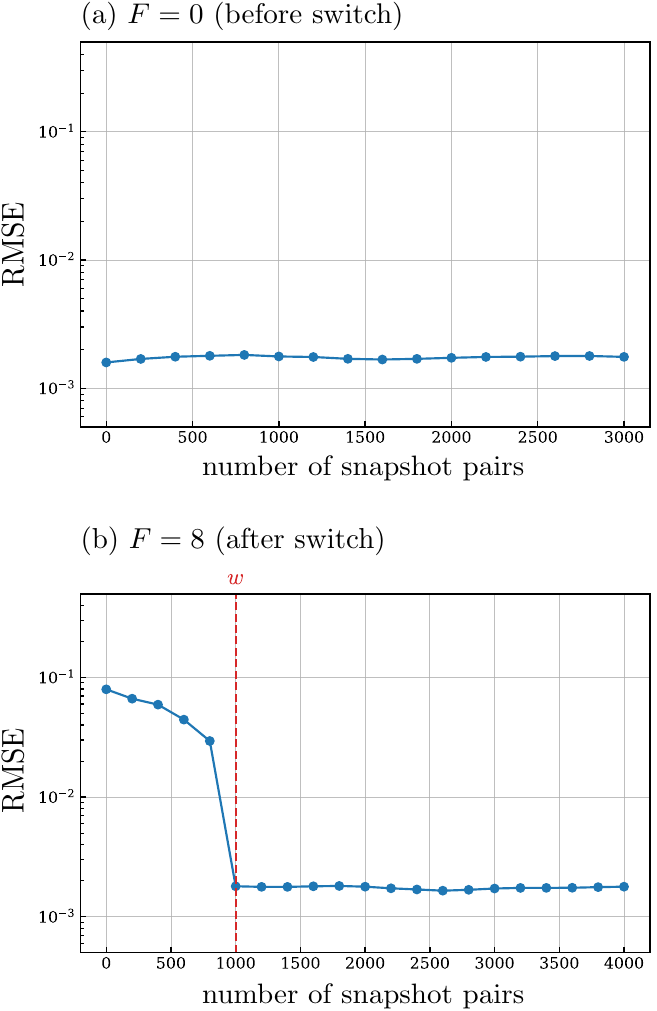}
    \caption{(Color online) RMSE of one-step state predictions during windowed online updating for the Lorenz--96 system, evaluated on 200 test pairs every 200 snapshot pairs.
(a) Prediction error for $F=0$, with the first 1,000 of the 4,000 training pairs used to initialize the window and the remaining pairs for online updating.
(b) Prediction error during continued online updating with 4,000 training pairs for $F=8$.
The horizontal axis shows the number of snapshot pairs processed after initialization in (a) and after the parameter switch in (b), and the vertical axis shows the RMSE on a logarithmic scale.}
    \label{fig:result_window_10dim}
  \end{figure}

  \subsection{Windowed incremental updates for the Lorenz--96 system}
  \label{ssec:window_lorenz_exp}
  Next, we present numerical results for the windowed incremental updates proposed in \cref{ssec:windowed_tt}.
  Although we confirmed the effectiveness of the windowed method for the coupled vdP oscillators, we omit these results and instead apply the method to the 10-dimensional Lorenz--96 system in \cref{eq:lorenz96}, with $F=0$ and $F=8$, to assess its performance on a higher-dimensional system.
  We use the same dictionary, data sets, and RMSE evaluation protocol as in \cref{ssec:incr_lorenz_exp}.
  Instead of applying a forgetting factor to previously processed data, we retain a fixed-size window of $w=1{,}000$ snapshot pairs and replace the oldest pair whenever a new pair arrives.
  All pairs within the current window have equal weight.
  We set the threshold parameters to $\epsilon_{\text{init}} = \epsilon_{\text{tt}} = \epsilon_{\text{svd}} = 10^{-5}$ and $\epsilon_{\text{pinv}} = 10^{-6}$.
  The TT cores are reorthonormalized every 10 updates, and the coefficient SVDs are recomputed from the retained coefficient matrices every $w$ updates.
  The TT representation is recompressed every 200 updates, with the TT ranks limited to at most 500 in the initialization and recompression.

  We initialize $\tsor{K}$ with the first 1,000 of the 4,000 training pairs for $F=0$ and update it using the remaining pairs.
  We then continue online updating with the 4,000 training pairs for $F=8$, retaining the current window and replacing its oldest pairs sequentially.

  \Cref{fig:result_window_10dim}(a) shows the RMSE during windowed online updating for $F=0$, and \cref{fig:result_window_10dim}(b) shows the RMSE for $F=8$.
  The dashed vertical line in panel (b) marks the point where $w=1{,}000$ new snapshot pairs have been added after the switch to $F=8$.
  At this point, the entire window consists of data generated with $F=8$.

  The RMSE remains small throughout the $F=0$ phase.
  This indicates that the $w=1{,}000$ snapshot pairs in the window are sufficient to approximate the Koopman operator for $F=0$ accurately.
  After the switch to $F=8$, the RMSE is higher than at the end of the $F=0$ phase and decreases as incoming data progressively replace the pre-switch data in the window.
  It decreases sharply when the entire window has been replaced and remains small during subsequent updates.
  This sharp decrease is consistent with the removal of data generated with $F=0$ from the window.
  These results show that the windowed method also adapts to the changed dynamics in the higher-dimensional system.

\section{Conclusion}
\label{sec:conclusion}
In this paper, we proposed an incremental TT decomposition method for online EDMD with weighted and windowed updates.
The method incrementally updates the TT bases and the SVD factors of the coefficient matrices to obtain an updated Koopman matrix in TT format.
For weighted updates, a compressed matrix avoids explicitly storing the growing matrices of right singular vectors.
Numerical experiments were performed on coupled vdP oscillators and a 10-dimensional Lorenz--96 system.
In both systems, both variants of the method adapted their one-step state predictions to changes in system parameters.
The Lorenz--96 experiments further demonstrated the effectiveness of the proposed method for a higher-dimensional system with a dictionary of size $4^{10}$.
In this setting, the dense Koopman matrix would have approximately $1.1\times 10^{12}$ entries, which makes it impractical to store explicitly.

This study provides a framework for online EDMD in the TT format;
however, some open problems remain.
One challenge is to control the growth of TT ranks as new data are added.
TT-ICE expands the TT basis when needed but does not remove existing basis directions, so the TT ranks increase as online updating proceeds.
This issue is particularly relevant for systems whose parameters change substantially, because basis directions associated with past dynamics may become redundant.
In the present method, we address this issue by periodically reorthonormalizing and recompressing the TT representation.
However, both procedures involve all TT cores and are therefore computationally expensive, which limits the efficiency gained by the incremental updates.
One possible approach is to keep the TT ranks fixed and optimize the TT cores using methods such as Riemannian gradient descent.
More generally, developing methods that adapt the TT representation and its ranks to changes in system parameters is an important direction for future research.
Another challenge is to apply the method to systems whose parameters vary continuously in time.
In the present experiments, we considered only a simple setting where the parameter is switched once at a prescribed time.
For continuously varying parameters, the forgetting factor and the window size would need to be chosen according to the rate of change.

\section*{Acknowledgments}
This work was supported by JST FOREST Program (Grant Number JPMJFR216K, Japan).

\appendix
\renewcommand{\theequation}{\thesection\textperiodcentered\arabic{equation}} 

\section{Incremental SVD algorithms}
\label{app:incr_svd}
  We review SVD updates for appending new data and replacing data in a fixed-size window, which are used in the proposed method in \cref{sec:proposed}.

  \subsection{Incremental SVD}
  \label{app:incr_svd_append}
  The SVD is a fundamental tool in linear algebra that decomposes a matrix into its singular values and singular vectors.
  In streaming applications, an existing SVD needs to be updated as new data arrive.
  Incremental SVD \cite{brand_2006_fast} performs these updates efficiently without recomputing the entire decomposition from scratch.
  Let $A_k \in \mathbb{R}^{m \times n}$ have the compact SVD $A_k = U_k \Sigma_k V_k^\ts$, where $U_k$ and $V_k$ have orthonormal columns and $\Sigma_k$ contains the positive singular values.
  We consider a general rank-one modification $A_{k+1} = A_k + \bm{a}\bm{b}^\ts$ for vectors $\bm{a}\in\mathbb{R}^m$ and $\bm{b}\in\mathbb{R}^n$.
  Its compact SVD $A_{k+1} = U_{k+1} \Sigma_{k+1} V_{k+1}^\ts$ can be updated as follows.
  First, assuming that the residuals $\bm p$ and $\bm q$ defined below are nonzero, we form the small matrix
  \begin{equation}
    \label{eq:incr_svd_small_matrix}
    S = \begin{bmatrix}
    \Sigma_k & 0\\
    0 & 0
    \end{bmatrix}
    + \begin{bmatrix}\bm{m} \\ \left\| \bm p \right\|_2\end{bmatrix}
    \begin{bmatrix}\bm{n} \\ \left\| \bm q \right\|_2\end{bmatrix}^\ts,
  \end{equation}
  where $\bm{m} = U_k^\ts \bm{a}, \bm{p} = \bm{a} - U_k \bm{m}, \bm{n} = V_k^\ts \bm{b},$ and $\bm{q} = \bm{b} - V_k \bm{n}$.
  If $S$ has the SVD $S = U_S \Sigma_S V_S^\ts$, the SVD factors of $A_{k+1}$ are updated as follows:
  \begin{equation}
    \label{eq:incr_svd_update}
    \begin{aligned}
      U_{k+1} &= \rowvec{U_k & \frac{\bm{p}}{\|\bm{p}\|_2}} U_S,\\
      \Sigma_{k+1} &= \Sigma_S,\\
      V_{k+1} &= \rowvec{V_k & \frac{\bm{q}}{\|\bm{q}\|_2}} V_S.
    \end{aligned}
  \end{equation}

  If $\bm p=\bm0$, we retain $U_k$ as the left basis and delete the last row of $S$ in \cref{eq:incr_svd_small_matrix}.
  If $\bm q=\bm0$, we retain $V_k$ as the right basis and delete the last column of $S$.
  We then compute a compact SVD of the reduced, possibly rectangular matrix and apply \cref{eq:incr_svd_update} with the corresponding basis extensions omitted.
  When both residuals are zero, $S=\Sigma_k+\bm m\bm n^\ts$.
  In all cases, the singular values and existing singular vectors are updated, and only nonzero singular values are retained.

  To append a new data vector $\bm{x} \in \mathbb{R}^m$, we seek the SVD of $A_{k+1} = \rowvec{A_k & \bm{x}}$.
  We first append a column of zeros to $A_k$ and then apply the rank-one update
  \begin{equation}
    \rowvec{A_k & \bm{0}} + \bm{a}\bm{b}^\ts,
  \end{equation}
  where $\bm{a} = \bm{x}$ and $\bm{b} = \rowvec{0 & \cdots & 0 & 1}^\ts \in \mathbb{R}^{n+1}$.
  In this case, $\rowvec{A_k & \bm{0}} = U_k \Sigma_k \rowvec{V_k^\ts & \bm{0}}$, so when applying \cref{eq:incr_svd_update}, we replace $V_k$ with $\begin{bmatrix}V_k\\ \bm{0}^\ts\end{bmatrix}$.
  The projections and residuals are then given by
  \begin{equation}
    \begin{gathered}
      \bm{m} = U_k^\ts \bm{x}, \quad \bm{p} = \bm{x} - U_k \bm{m},\\
      \bm{n} = \rowvec{V_k^\ts & \bm{0}} \begin{bmatrix}0 \\ \vdots \\ 0 \\ 1\end{bmatrix} = \bm{0},
      \quad \bm{q} = \begin{bmatrix}0 \\ \vdots \\ 0 \\ 1\end{bmatrix} - \rowvec{V_k \\ \bm{0}^\ts} \bm{n} = \begin{bmatrix}0 \\ \vdots \\ 0 \\ 1\end{bmatrix}.
    \end{gathered}
  \end{equation}
  As a result, the small matrix $S$ is given by
  \begin{equation}
    \label{eq:incr_svd_append_small_matrix}
    S = \begin{bmatrix}
    \Sigma_k & 0\\
    0 & 0
    \end{bmatrix}
    + \begin{bmatrix}\bm{m} \\ \left\| \bm p \right\|_2\end{bmatrix}
    \begin{bmatrix}\bm{0} \\ 1\end{bmatrix}^\ts
    = \begin{bmatrix}
    \Sigma_k & \bm{m}\\
    \bm{0} & \left\| \bm p \right\|_2
    \end{bmatrix},
  \end{equation}
  and, when $\|\bm p\|_2>0$, the SVD factors are updated as
  \begin{equation}
    \label{eq:incr_svd_append_update}
    \begin{aligned}
      U_{k+1} &= \rowvec{U_k & \frac{\bm{p}}{\|\bm{p}\|_2}} U_S,\\
      \Sigma_{k+1} &= \Sigma_S,\\
      V_{k+1} &= \rowvec{V_k & \bm{0} \\ \bm{0} & 1} V_S.
    \end{aligned}
  \end{equation}

  Here, $\bm q$ is the standard basis vector corresponding to the new column, so $\|\bm q\|_2=1$ and only the left residual $\bm p$ can be zero, which occurs when $\bm x$ lies in the column space of $U_k$.
  If $\bm p=\bm0$, we delete the last row of \cref{eq:incr_svd_append_small_matrix}, giving $S=\rowvec{\Sigma_k & \bm m}$.
  After computing its compact SVD, we set $U_{k+1}=U_kU_S$; the updates of $\Sigma_{k+1}$ and $V_{k+1}$ retain the forms in \cref{eq:incr_svd_append_update}.
  In \cref{ssec:weighted_tt}, this update is applied with $(U_k,\Sigma_k,V_k,\bm x) = (\widebar{U}_{X,t},\rho\Sigma_{X,t},V_{X,t},\bm c_t)$, and $S$ and $V_S$ are denoted by $S_X$ and $V_{X,S}$.

  \subsection{Windowed incremental SVD}
  \label{app:windowed_svd}
  To maintain a fixed-size window, we replace the oldest column of $A_k \in \mathbb{R}^{m \times w}$, where $w$ is the window size, with a new data vector $\bm x \in \mathbb{R}^m$:
  \begin{equation}
    A_{k+1} = A_k + \bm{a} \bm{e}_j^\ts, \quad \bm{a} = \bm{x} - A_k\bm{e}_j,
  \end{equation}
  where $j$ is the index of the oldest column and $\bm{e}_j \in \mathbb{R}^w$ is the $j$th standard basis vector.
  This is the general rank-one modification in \cref{app:incr_svd_append} with $\bm b = \bm e_j$, so the SVD of $A_{k+1}$ is updated by \cref{eq:incr_svd_small_matrix,eq:incr_svd_update}.
  Unlike in the column-append case, both residuals can be zero:
  $\bm p = \bm 0$ when $\bm a$ lies in the column space of $U_k$, and $\bm q = \bm 0$ when $\bm e_j$ lies in the column space of $V_k$, for example when $V_k$ has $w$ columns.
  These cases are handled as described in \cref{app:incr_svd_append}.
  In \cref{ssec:windowed_tt}, this update is applied with $(U_k,\Sigma_k,V_k,\bm x) = (\widebar{U}_{X,t},\Sigma_{X,t},V_{X,t},\bm c_t)$.

\section{Reorthonormalization and recompression}
\label{app:reorth_recomp}
  We describe the auxiliary procedures mentioned in \cref{ssec:weighted_tt,ssec:windowed_tt}.
  They are applied to the $X$ and $Y$ factors separately, and we describe them for the $X$ factors.

  \subsection{Reorthonormalization of the TT bases}
  \label{app:reorth}
  Every $N_{\text{orth}}$ updates, we reorthonormalize the TT basis after the TT-ICE step and before the coefficient SVD update.
  As in the left-orthonormalization step of the TT-SVD algorithm \cite{oseledets_2011_tensortrain}, we apply QR decompositions to the left matricizations of the TT cores from the first core to the last.
  Each triangular factor is multiplied into the next core.
  The QR decomposition of the last core yields a matrix $R$ such that
  \begin{equation}
    \tsor{U}_{X,t} = \tsor{U}'_{X,t} R,
  \end{equation}
  where all cores of $\tsor{U}'_{X,t}$ are left-orthonormal.
  In the new basis $\tsor{U}'_{X,t}$, the coefficient matrix and the new coefficient vector become $RC_{X,t}$ and $R\bm c_t$, respectively.
  To update the SVD factors accordingly, we compute the truncated SVD
  \begin{equation}
    R\widebar{U}_{X,t}\Sigma_{X,t} \approx \widebar{U}'_{X,t}\Sigma'_{X,t}T_X^\ts
  \end{equation}
  using the criterion in \cref{eq:coeff_svd_truncation}.
  Since $RC_{X,t} = R\widebar{U}_{X,t}\Sigma_{X,t}V_{X,t}^\ts \approx \widebar{U}'_{X,t}\Sigma'_{X,t}(V_{X,t}T_X)^\ts$, we replace $\tsor{U}_{X,t}$, $\widebar{U}_{X,t}$, $\Sigma_{X,t}$, and $V_{X,t}$ with $\tsor{U}'_{X,t}$, $\widebar{U}'_{X,t}$, $\Sigma'_{X,t}$, and $V_{X,t}T_X$, respectively.
  We then perform the coefficient SVD update with $R\bm c_t$.

  In the weighted variant, $V_{X,t}$ is not stored, and $T_X$ is absorbed into the right factor of the subsequent column-append update.
  Since $V_{X,t+1}$ is obtained from $V_{X,t}T_X$ by \cref{eq:coeff_v_update}, the update of $W_t$ in \cref{ssec:weighted_tt} uses
  \begin{equation}
    \begin{bmatrix}
      T_X & 0\\
      0 & 1
    \end{bmatrix} V_{X,S}
  \end{equation}
  in place of $V_{X,S}$, and analogously for the $Y$ factors.
  In the windowed variant, we explicitly update $V_{X,t} \leftarrow V_{X,t}T_X$ and $C_{X,t} \leftarrow RC_{X,t}$.

  \subsection{Recompression of the TT representation}
  \label{app:recomp}
  Every $N_{\text{rc}}$ updates, after both the $X$ and $Y$ factors have been updated, we recompress the TT representation.
  The recompression consists of three steps: we form a TT that represents the weighted left singular vectors, round it to reduce the TT ranks, and recover the TT basis and the coefficient SVD factors from the rounded TT.

  \begin{enumerate}[label=(\roman*), leftmargin=*]
    \item \emph{Forming the TT of the weighted left singular vectors.}
    Let $\tsor{U}_{X,t}$ be the TT basis.
    We regard $\widebar{U}_{X,t}\Sigma_{X,t}$ as an additional core with a mode of size one and form
    \begin{equation}
      \label{eq:recomp_weighted_tt}
      \tsor{G}_{X,t} = \matbb{\tsor{U}_{X,t}^{(1)}} \otimes \cdots \otimes \matbb{\tsor{U}_{X,t}^{(d)}} \otimes \matbb{\widebar{U}_{X,t}\Sigma_{X,t}},
    \end{equation}
    which represents $\tsor{U}_{X,t}\widebar{U}_{X,t}\Sigma_{X,t}$ as a TT with $d+1$ cores.
    Since $\tsor{\Psi}(X_t) = \tsor{G}_{X,t}V_{X,t}^\ts$ and $V_{X,t}$ has orthonormal columns, $\|\tsor{G}_{X,t}\|_F = \|\tsor{\Psi}(X_t)\|_F$.

    \item \emph{TT rounding.}
    We round $\tsor{G}_{X,t}$ using the TT rounding algorithm \cite{oseledets_2011_tensortrain}.
    We first left-orthonormalize all cores by QR decompositions from the first core to the last.
    We then sweep from the last core to the second.
    For each core, we compute the SVD of its right matricization, discard the singular values whose root sum of squares does not exceed $\epsilon_{\text{rc}}\|\tsor{G}_{X,t}\|_F/\sqrt{d}$, keep the right singular vectors as the new core, and multiply the remaining factors into the preceding core.
    The last index of $\tsor{G}_{X,t}$, which corresponds to the singular values, is not truncated.
    The resulting TT $\widetilde{\tsor{G}}_{X,t}$ satisfies $\|\tsor{G}_{X,t} - \widetilde{\tsor{G}}_{X,t}\|_F \le \epsilon_{\text{rc}}\|\tsor{G}_{X,t}\|_F$ \cite{oseledets_2011_tensortrain}.
    When an upper bound $r_{\max}$ on the TT ranks is specified, each TT rank is additionally limited to $r_{\max}$, in which case this error bound no longer holds.

    \item \emph{Recovering the factors.}
    We left-orthonormalize $\widetilde{\tsor{G}}_{X,t}$ again, so that it takes the form
    \begin{equation}
      \widetilde{\tsor{G}}_{X,t} = \matbb{\tsor{U}_{X,t}^{\prime(1)}} \otimes \cdots \otimes \matbb{\tsor{U}_{X,t}^{\prime(d)}} \otimes \matbb{G_{X,t}},
    \end{equation}
    where the first $d$ cores are left-orthonormal and form the new TT basis $\tsor{U}'_{X,t}$, and $G_{X,t}$ is the last core viewed as a matrix.
    We then compute the truncated SVD $G_{X,t} \approx \widebar{U}'_{X,t}\Sigma'_{X,t}T_X^\ts$ using the criterion in \cref{eq:coeff_svd_truncation}, which gives $\tsor{U}_{X,t}\widebar{U}_{X,t}\Sigma_{X,t} \approx \tsor{U}'_{X,t}\widebar{U}'_{X,t}\Sigma'_{X,t}T_X^\ts$.
  \end{enumerate}

  Accordingly, we replace $\tsor{U}_{X,t}$, $\widebar{U}_{X,t}$, $\Sigma_{X,t}$, and $V_{X,t}$ with $\tsor{U}'_{X,t}$, $\widebar{U}'_{X,t}$, $\Sigma'_{X,t}$, and $V_{X,t}T_X$, respectively.
  In the weighted variant, this corresponds to the update $W_t \leftarrow T_Y^\ts W_t T_X$.
  In the windowed variant, we update $V_{X,t} \leftarrow V_{X,t}T_X$ and replace the retained coefficient matrix with its approximation $C_{X,t} \leftarrow \widebar{U}'_{X,t}\Sigma'_{X,t}(V_{X,t}T_X)^\ts$.
  In the numerical experiments, we set $\epsilon_{\text{rc}} = \epsilon_{\text{tt}}$.

  \subsection{Recomputation of the coefficient SVD in the windowed variant}
  \label{app:refresh}
  In the windowed variant, every $N_{\text{ref}}$ updates, we recompute $\widebar{U}_{X,t}$, $\Sigma_{X,t}$, and $V_{X,t}$ from the retained coefficient matrix $C_{X,t}$ by the truncated SVD with the criterion in \cref{eq:coeff_svd_truncation}.
  Because new coefficient vectors are written into $C_{X,t}$ without truncation, this recomputation removes the errors accumulated in the repeated truncated rank-one updates and restores the orthonormality of $V_{X,t}$.
  After a recompression, however, $C_{X,t}$ itself is replaced by its approximation, so the components discarded in the recompression are not recovered.

  In the numerical experiments, we set $N_{\text{orth}} = 10$ and $N_{\text{ref}} = w$; the values of $N_{\text{rc}}$ and $r_{\max}$ are given in \cref{sec:experiments}.

\section{Initialization used in the numerical experiments}
\label{app:init}
  We describe the initialization used in the numerical experiments in \cref{sec:experiments}, which computes the factors in \cref{ssec:weighted_tt} from an initial batch of $\ndata^{(0)}$ snapshot pairs using the global SVD in TT format \cite{nuske_2021_tensorbased}.
  We first represent $\tsor{\Psi}(X_0)$ exactly in TT format by summing the rank-one dictionary tensors of the initial snapshots, each multiplied by a standard basis vector of $\mathbb{R}^{\ndata^{(0)}}$ along an additional data mode.
  The resulting TT representation has $d+1$ cores $\tsor{\Psi}^{(1)},\ldots,\tsor{\Psi}^{(d+1)}$, the last of which corresponds to the data mode and is a reshaped identity matrix.
  Following Algorithm~3 of \cite{nuske_2021_tensorbased}, we then process the cores sequentially and truncate each core as soon as it is formed.
  For $k=1,\ldots,d-1$, we compute the truncated SVD
  \begin{equation}
    \mathcal{L}(\tsor{\Psi}^{(k)}) \approx U_k\Sigma_k V_k^\ts,
  \end{equation}
  set the $k$th core of $\tsor{U}_{X,0}$ to a reshaped version of $U_k$, and multiply $\Sigma_k V_k^\ts$ into the next core by replacing $\mathcal{R}(\tsor{\Psi}^{(k+1)})$ with $\Sigma_k V_k^\ts\mathcal{R}(\tsor{\Psi}^{(k+1)})$.
  The TT rank $r_k$ is thus determined by the truncation at the $k$th step.
  When computing the truncated SVD, we use a truncation parameter $\epsilon_{\text{init}}$ and determine the rank from the tail sums of the squared singular values; specifically, we choose the largest $j$ satisfying
  \begin{equation}
    \label{eq:svd_truncation}
    \epsilon_{\text{init}} < \frac{\sqrt{d}\,\sqrt{\sum_{i \ge j}\sigma_i^2}}{\|\tsor{\Psi}(X_0)\|_F},
  \end{equation}
  where $\sigma_1 \ge \sigma_2 \ge \cdots$ are the singular values, and retain the $j$ leading singular values and the corresponding singular vectors.
  The discarded singular values at each core therefore satisfy $\sqrt{\sum_{i > j}\sigma_i^2} \le \epsilon_{\text{init}}\|\tsor{\Psi}(X_0)\|_F/\sqrt{d}$, analogously to the TT-SVD algorithm \cite{oseledets_2011_tensortrain}.
  For the $d$th core, we compute the truncated SVD $\mathcal{L}(\tsor{\Psi}^{(d)}) \approx U_d\Sigma_d V_d^\ts$ using the same criterion and set the $d$th core of $\tsor{U}_{X,0}$ to a reshaped version of $U_d$.
  Unlike for the preceding cores, we do not multiply $\Sigma_d V_d^\ts$ into the next core, which is the data core.
  Instead, we retain $\Sigma_d$ as a diagonal matrix and multiply only $V_d^\ts$ into the data core; since the data core is a reshaped identity matrix, the result is $V_d^\ts$ itself.
  This gives $\tsor{\Psi}(X_0) \approx \tsor{U}_{X,0}\Sigma_d V_d^\ts$, where all cores of $\tsor{U}_{X,0}$ are left-orthonormal.
  In the notation of \cref{eq:dict_tt_svd_incr,eq:coeff_svd}, we therefore set $C_{X,0} = \Sigma_d V_d^\ts$, $\widebar{U}_{X,0} = I$, $\Sigma_{X,0} = \Sigma_d$, and $V_{X,0} = V_d$, and apply the subsequent online updates to this truncated representation.
  The factors of $\tsor{\Psi}(Y_0)$ are obtained in the same way.
  We then compute $W_0 = V_{Y,0}^\ts V_{X,0}$ and discard $V_{X,0}$ and $V_{Y,0}$.

\section{Truncation criteria and thresholds used in the numerical experiments}
\label{app:truncation}

  \subsection{Expansion of the TT bases}
  In the numerical experiments, we decide whether to expand each core in the TT-ICE step in \cref{ssec:weighted_tt} based on the size of its residual relative to the norm of the new dictionary tensor.
  Let $\bm r_k$ denote the residual for the $k$th core computed in \cref{alg:tt_ice}.
  If $\bm r_k$ is discarded, the resulting error in the full dictionary tensor is the residual extended by the remaining one-dimensional dictionaries,
  \begin{equation}
    \bm r_k \otimes \bm{\psi}_{k+1}(x_{t+1,k+1}) \otimes \cdots \otimes \bm{\psi}_d(x_{t+1,d}),
  \end{equation}
  because the preceding cores are left-orthonormal.
  Since the norm of a tensor product of vectors is the product of their norms, this error has Frobenius norm $\|\bm r_k\|_2\prod_{j=k+1}^{d}\|\bm{\psi}_j(x_{t+1,j})\|_2$.
  Since $\tsor{\Psi}(\bm x_{t+1})$ is a rank-one tensor, $\|\tsor{\Psi}(\bm x_{t+1})\|_F = \prod_{j=1}^{d}\|\bm{\psi}_j(x_{t+1,j})\|_2$.
  We therefore expand the $k$th core only if
  \begin{equation}
    \label{eq:tt_expansion_criterion}
    \begin{aligned}[b]
      \frac{\sqrt{d}\,\|\bm r_k\|_2\prod_{j=k+1}^{d}\|\bm{\psi}_j(x_{t+1,j})\|_2}{\|\tsor{\Psi}(\bm x_{t+1})\|_F}
      &= \frac{\sqrt{d}\,\|\bm r_k\|_2}{\prod_{j=1}^{k}\|\bm{\psi}_j(x_{t+1,j})\|_2}\\
      &> \epsilon_{\text{tt}},
    \end{aligned}
  \end{equation}
  where $\epsilon_{\text{tt}}$ is a prescribed threshold.
  The factor $\sqrt{d}$ distributes the tolerance over the $d$ cores, analogously to the TT-SVD algorithm \cite{oseledets_2011_tensortrain}.
  If the criterion is not satisfied, the residual is discarded, and the new data vector is represented by its projection onto the existing basis of that core.

  \subsection{Truncation of the coefficient SVDs}
  In the numerical experiments, we truncate small singular values after computing the SVD of the small matrix $S_X = U_{X,S}\Sigma_{X,S}V_{X,S}^\ts$ in the coefficient SVD updates in \cref{ssec:weighted_tt,ssec:windowed_tt}, and analogously for the $Y$ factors.
  This prevents the number of singular vectors from growing with negligible contributions.
  Let $\sigma_1 \ge \sigma_2 \ge \cdots$ denote the diagonal entries of $\Sigma_{X,S}$.
  Using a truncation parameter $\epsilon_{\text{svd}}$, we retain only the singular values satisfying
  \begin{equation}
    \label{eq:coeff_svd_truncation}
    \frac{\sigma_i}{\sigma_1} > \epsilon_{\text{svd}},
  \end{equation}
  together with the corresponding columns of $U_{X,S}$ and $V_{X,S}$.
  The same criterion is used when the coefficient SVD is recomputed from $C_{X,t}$ in the windowed variant.

  \subsection{Pseudoinverse of the singular values}
  When computing $\Sigma_{X,t}^{-1}$ in the Koopman matrix, we invert only the singular values satisfying $\sigma_i/\sigma_1 > \epsilon_{\text{pinv}}$ and set the remaining reciprocals to zero.

\end{document}